\documentclass[conference]{IEEEtran}
\usepackage[T1]{fontenc}
\usepackage[utf8]{inputenc}
\usepackage{amsmath,amssymb}
\usepackage{booktabs,array,tabularx}
\usepackage{graphicx}
\usepackage{tikz}
\usetikzlibrary{arrows.meta,positioning}
\usepackage{cite}
\usepackage[hidelinks]{hyperref}
\usepackage{url}
\usepackage{microtype}
\hypersetup{pdftitle={Sader at FinReason Cup 2026: Exact Financial Computation and Audit Verification from Structured Evidence},pdfauthor={Tao Yan and Wentao Song},pdfsubject={Author-prepared manuscript for public preprint distribution},pdfkeywords={financial reasoning, XBRL, exact arithmetic, audit verification}}
\newcommand{\sys}{Sader}
\newcommand{\acc}{\operatorname{ACC}}
\newcommand{\rankscore}{s_{\theta}}
\newcommand{\draftdate}{November 2, 2026}
\title{Sader at FinReason Cup 2026:\\Exact Financial Computation and\\Audit Verification from Structured Evidence}
\author{\IEEEauthorblockN{Tao Yan, Wentao Song}
\IEEEauthorblockA{Renmin University of China\\Beijing, China\\2024201434@ruc.edu.cn}}

\IEEEoverridecommandlockouts
\IEEEaftertitletext{%
\begin{center}
\begin{minipage}{0.96\textwidth}
\footnotesize
\textit{Revised author preprint based on the FinReason Cup 2026 Working Notes. This paper is not published in the conference proceedings.}\\[0.4em]
\copyright\ 2026 IEEE. Personal use of this material is permitted. Permission from IEEE must be obtained for all other uses, in any current or future media, including reprinting/republishing this material for advertising or promotional purposes, creating new collective works, for resale or redistribution to servers or lists, or reuse of any copyrighted component of this work in other works.
\end{minipage}
\end{center}\vspace{0.6em}}

\begin{document}
\maketitle
\bstctlcite{bstctl}

\begin{abstract}
When can a financial answer change even though its underlying facts stay fixed? We study two sources of variation in \sys{}, our submission to FinReason Cup 2026. For Task 1, reviewed programs separate exact rational calculations from rounded checkpoints. After adapting the programs to publicly visible Test questions, the system answers 927 of 928 correctly. Feeding displayed checkpoints back into the programs changes two final answers in 3,190 publicly labeled questions. Both are risk classifications that cross a decision threshold. For Task 3, we reconstruct financial facts from XBRL documents and rank eligible sign repairs. The system achieves 93.97\% Test accuracy (639/680), with 23 of 41 errors in dimensional verification. Among 46 queries with multiple candidate values, reordering facts changes the prediction for ten. Fixing the rank among eligible values reduces this count to two. Fixing only the position among all target facts leaves eleven sensitive queries. All 13 candidate pairs in the public ranking subset tie in label frequency. These findings show why measuring order sensitivity adds information that accuracy on ambiguous labels cannot provide.
\end{abstract}

\begin{IEEEkeywords}
financial reasoning, financial auditing, XBRL, exact arithmetic, candidate ranking, reproducibility
\end{IEEEkeywords}

\section{Introduction}
Consider a risk score of $3.33\times1.5=4.995$. A report that displays $5.00$ can be correct even though the score falls below a decision threshold of five. A similar distinction arises in financial auditing. Two segment amounts may sum exactly to a reported subtotal without accounting for the entire entity. In both settings, verifying the displayed number alone misses a condition needed to interpret it.

FinQA pairs financial questions with annotated reasoning programs~\cite{chen-etal-2021-finqa}. TAT-QA requires combining evidence from tables and text~\cite{zhu-etal-2021-tat}. FinReason Cup 2026~\cite{finreason2026overview} lets us study two further questions. In Task 1~\cite{finreason2026task1overview}, can displaying a correct intermediate result still lead to a wrong final decision? In Task 3~\cite{finreason2026task3overview}, can a solver change its selection when only the order of reported facts changes?

We answer both questions by replaying the systems developed by our team, \texttt{sader} (Table~\ref{tab:contributions}). We hold the financial program fixed while varying the precision passed between steps. We then hold the reported facts fixed while varying their XML order. A separate analysis shows why every deterministic choice among the available candidates attains the same public ranking accuracy. We distinguish these diagnostics from official scores throughout.

\begin{table}[t]
\caption{How each system uses established methods and where its conclusions apply.}
\label{tab:contributions}
\centering\small
\begin{tabularx}{\columnwidth}{l>{\raggedright\arraybackslash}X>{\raggedright\arraybackslash}X}
\toprule
Task & Reused foundations & Our integration and boundary\\
\midrule
1 & Program execution and rational arithmetic & Reviewed structure library with separate checkpoint rendering and branch audits on visible inputs, including Test questions.\\
3 & XBRL context matching and logistic ranking & Two rankers choose among eligible sign repairs. Scope rules depend on the supplied excerpts.\\
\bottomrule
\end{tabularx}
\end{table}

\section{Tasks, Data, and Evaluation Protocol}
\label{sec:protocol}
\subsection{Task 1: Financial Programs and Checkpoints}
Task 1 is associated with FinChain, a symbolic benchmark for verifiable financial reasoning~\cite{xie-etal-2026-finchain}. Table~\ref{tab:data} lists the splits. Local development has public labels for implementation checks. Online development is a separate artifact returning competition scores.

Each question specifies the required answer representation and, when applicable, intermediate result slots. We evaluate both the final answer and each requested slot. Public training and local development labels are available during method construction, so their results measure fit and implementation consistency rather than independent generalization.

\subsection{Task 3: Audit Evidence and Numeric Pairs}
Task 3 is linked to FinAuditing and the broader Herculean financial-intelligence benchmark~\cite{wang2026finauditing,peng2026herculeanagenticbenchmarkfinancial}. The released Practice set contains 332 labeled cases. The corrected September 28 competition release contains 680 development and 680 Test cases, with answers withheld. The ranked inputs do not supply a rule label to the solver. Predictions contain a case identifier and two strings, \texttt{extracted\_value} and \texttt{calculated\_value}.

Inputs use eXtensible Business Reporting Language (XBRL) and include instance facts, calculation and definition linkbases, labels, and taxonomy excerpts. Instances report values, calculation relationships connect amounts, and definition relationships describe dimensional scope. A relationship alone does not establish the requested audit target.

\begin{table}[t]
\caption{Data and permitted use in our experiments. ``Public'' indicates label availability, not an independent evaluation split.}
\label{tab:data}
\centering\small
\begin{tabular}{llrl}
\toprule
Task & Split & Cases & Use / labels\\
\midrule
1 & Train & 2,900 & Program development, public\\
1 & Local dev. & 290 & Implementation checks, public\\
1 & Online dev. & 580 & Aggregate feedback, hidden\\
1 & Test & 928 & Visible input adaptation, hidden\\
3 & Practice & 332 & Rules and ranking, public\\
3 & Development & 680 & Policy selection, hidden\\
3 & Test & 680 & Final prediction, hidden\\
\bottomrule
\end{tabular}
\end{table}

\subsection{Evidence Boundaries and External Resources}
Task 1 programs read the numbers and conditions in the current question. They do not retrieve answers by case identifier. Task 3 financial values come from the materials supplied with the current case. We use public generic Data Quality Committee (DQC) rules~\cite{dqc} and, for a separate validation study, generic taxonomy schemas. We do not obtain financial answers from external filing findings, hidden labels, or mappings between company identity and answers. Identifiers are used for output alignment and audit records.

The Task 3 ranker uses only Practice labels for parameter fitting. Exact-query hashes are used to group duplicate inputs before validation, but hashes, company identifiers, and case identifiers are not model features. Development scores guide policy selection, which is reported separately from model training.

\subsection{Metrics and Result Status}
For Task 1, we report public-label counts separately from official development and Test metrics. The archived development leaderboard confirms both scores as 1.0~\cite{finreason2026task1development}. Test ranking uses the descending tuple (Combined FAC, Hidden FAC, Combined checkpoint), with six-decimal round-half-even quantization. The two combined metrics give equal weight to the seen and hidden Test strata using the scorer's macro-averaging rules. They are neither development/Test averages nor simple case-count accuracies~\cite{finreason2026task1results}. Our retained Test receipt does not identify an archive hash, so the published team result cannot independently establish an exact file binding.

For Task 3, we distinguish the deterministic Practice scorer, provisional feedback, and completed official development judging. The toolkit defines $N$ evaluated cases and $V$ valid judge labels. The four valid outcomes are A (correct), S (structural error), E (extraction error), and C (calculation error). Let $A$ also denote the number of correct-category labels. Its metrics are
\begin{equation}
\acc=100\frac{A}{V},\qquad J=100\frac{V}{N},
\label{eq:coverage}
\end{equation}
where $J$ is the reported parsing success rate, which we call judge coverage. It concerns judge labels, not submission-file validity. Structural, extraction, and calculation error rates likewise use $V$ as denominator. An extraction-error rate of zero does not independently certify every extracted fact. We report completed official receipts and their coverage. Provisional values are not used for model selection in the tables.

Result tables use official snapshots archived on \draftdate. The precision replay, individual order-feature controls, and missing-judgment bounds are post-competition analyses. Final scores come from the official results pages~\cite{finreason2026task1results,finreason2026task3results}. Task 3 Test uses \texttt{openai/gpt-5-mini}, prompt \texttt{finmr-judge-v1}, evaluation version 1.1. The organizers report evaluation over all 680 cases with no excluded cases. Equal Test ACC receives a shared rank. Error rates order rows within a tie. The public result omits submission hashes. We associate the team result with v30 using its local acceptance record and the team's confirmation that no later Test upload occurred.

\section{System Overview}
\label{sec:overview}
\begin{figure}[t]
\centering
\begin{tikzpicture}[
box/.style={draw,rounded corners=2pt,align=center,font=\footnotesize,minimum height=10mm,text width=3.45cm},
arr/.style={-{Latex[length=1.7mm]},thick},node distance=4mm]
\node[box] (a) {Task 1 question\\values and output contracts};
\node[box,right=4mm of a] (b) {Task 3 evidence\\facts and relationships};
\node[box,below=of a] (c) {Structure matching\\reviewed program};
\node[box,below=of b] (d) {Candidate construction\\arithmetic and scope};
\node[box,below=of c] (e) {Exact execution\\independent slot rendering};
\node[box,below=of d] (f) {Scope constraints\\two-ranker fusion};
\node[box,below=of e] (g) {Program traces\\identity and branch checks};
\node[box,below=of f] (h) {Evidence traces\\scope and completeness};
\draw[arr] (a)--(c);\draw[arr] (b)--(d);
\draw[arr] (c)--(e);\draw[arr] (d)--(f);
\draw[arr] (e)--(g);\draw[arr] (f)--(h);
\node[draw,rounded corners=2pt,align=center,font=\footnotesize,below=6mm of g.south east,anchor=north,text width=7.1cm,minimum height=8mm,xshift=2mm] (out) {Official format validation and frozen artifacts\\Submission predictions remain separate from audit traces};
\draw[arr] (g.south)--(g.south |- out.north);
\draw[arr] (h.south)--(h.south |- out.north);
\end{tikzpicture}
\caption{Two implementations sharing a traceable execution workflow. The final predictor does not call a language model.}
\label{fig:pipeline}
\end{figure}
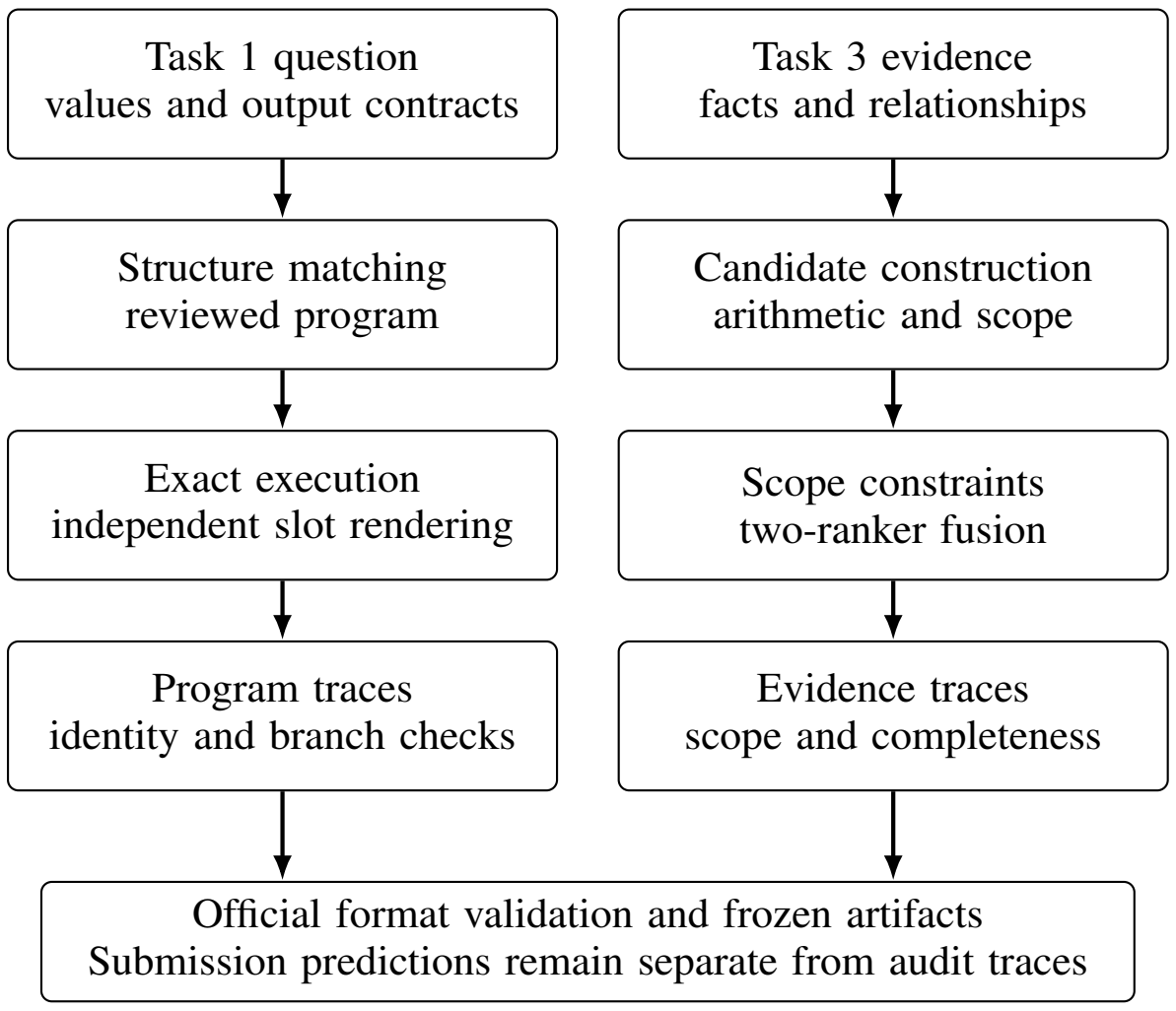

Figure~\ref{fig:pipeline} separates interpretation, execution, and validation. Each pipeline writes a compact submission and a separate audit trace.

The implementation retains unsupported or ambiguous situations in the trace instead of presenting every selected value as uniquely established. Submission contracts nevertheless require task-specific output behavior. Task 1 unsupported structures produce an explicit unsolved result. Task 3 requires an output for every case and prescribes the string \texttt{0} when a value cannot be determined. We distinguish this serialization fallback from an observed financial zero in the trace.

\section{Task 1: Exact Financial Computation}
\label{sec:task1}
\subsection{Structure Matching and Program Selection}
The parser removes the answer-format suffix from the question body and normalizes numerical spans to a common marker. Selected categorical fields are normalized separately, while their actual values remain available to the execution environment. A signature indexes a reviewed program. The training-derived library covers 290 formula or condition structures.

The program library contains fixed expressions written for the visible question structures. The solver extracts numerical literals into an ordered environment and parses Boolean flags and categorical fields explicitly. Programs may use earlier intermediate values, financial present-value helpers, minimum or maximum operators, and conditional choice functions. The question text itself is never executed as Python code. Case identifiers do not determine the program's numerical outputs.

We added 123 structure indices after examining the public Test questions. These include wording, Boolean, and document-category variants, so 123 should not be interpreted as a count of entirely distinct financial formulas. In the 928-case Test execution, 578 cases route to training-derived programs and 350 to the public-Test adaptation library. These are implementation routing counts, not the official seen/hidden task categories.

This is input-visible adaptation, not a clean evaluation of unseen wording or zero-shot template generalization. An unrecognized paraphrase can remain unsolved even when it expresses a supported formula.

\subsection{Exact Arithmetic and Output Contracts}
Numerical literals and program constants are represented as rational numbers. If a program produces intermediate results $z_1,\ldots,z_k$ and final answer $a$, the computation proceeds as
\begin{equation}
z_i=f_i(x,z_1,\ldots,z_{i-1}),\qquad
a=f_{k+1}(x,z_1,\ldots,z_k).
\end{equation}
The submitted slot $i$ is $R_i(z_i)$, where $R_i$ is the rounding and representation contract for that slot. Crucially, later expressions use $z_i$, not $R_i(z_i)$. The final answer is rendered independently using its own contract.

The opening example comes from a public training question with both override flags set to false. The required checkpoint is $5.00$ under half-up rounding. The exact score $4.995$ falls below the medium-risk threshold of five, so the correct decision is standard risk. Reusing the displayed value changes the decision to medium risk while leaving the displayed checkpoint correct. Section~\ref{sec:precision} measures how frequently this occurs.

Exact output contracts use the toolkit's exact-text representation. Decimal output contracts use its half-up rendering rule. Boolean and categorical answers retain the required representations. Conditions and feasibility comparisons are evaluated before output rounding, including strict inequalities, ties, and branch priorities.

Square roots are handled separately. Perfect-square rational operands yield exact rational roots. Other roots are approximated with 100-digit decimal precision before subsequent processing. Thus, ``exact computation'' refers to the rational portion of the pipeline and does not claim symbolic exactness for every irrational operation.

\subsection{Verification Beyond Matching Public Labels}
Public labels provide immediate checks for answers and requested slots. We also substitute inverse solutions back into financial equations, independently simulate cash flows by period, and check decision rules by enumerating feasible alternatives with explicit tie-breaking priorities.

Across the 123 new structure indices, 55 have equation-substitution or constraint checks, 36 have a second decision implementation, and 32 have a second forward-computation implementation. The latter two reviews cover 185 actual Test questions and 775 distinct synthetic decision variants. Some synthetic variants lie outside the original question-generation constraints. They test branch consistency and are not additional benchmark examples.

These checks have different strengths. Substitution can reveal an algebraic error without deciding whether a phrase refers to a discount factor or its inverse. Two independently coded computations can agree because they share the same semantic interpretation. Accordingly, consistency checks are reported as implementation evidence, not hidden-Test accuracy.

\begin{table}[t]
\caption{Task 1 independent checks on public-Test adaptations. Structure counts partition the 123 added indices. Checks do not use hidden answers.}
\label{tab:t1checks}
\centering\small
\begin{tabularx}{\columnwidth}{>{\raggedright\arraybackslash}Xr>{\raggedright\arraybackslash}X}
\toprule
Check & Indices & Error targeted\\
\midrule
Equation substitution / constraints & 55 & Inversion or feasibility mistakes\\
Separate decision implementation & 36 & Branch, tie, or priority mistakes\\
Separate forward implementation & 32 & Formula or cash-flow mistakes\\
\bottomrule
\end{tabularx}
\end{table}

Table~\ref{tab:t1checks} records which programs were checked. We have no hidden-label comparison with an unreviewed system or a system using rounded intermediates.

\section{Task 3: Evidence-Based Audit Verification}
\label{sec:task3}
\subsection{Fact Reconstruction and Context Matching}
The solver extracts the target concept and requested period from the question. It parses supplied XML fragments into facts and context records. A fact can be represented as
\begin{equation}
f=(c,e,p,u,d,v,\delta),
\end{equation}
where $c$ is the concept, $e$ the entity, $p$ the instant or duration, $u$ the unit, $d$ the dimensional assignment, $v$ the value, and $\delta$ the reported precision metadata. Context equivalence uses these semantic aspects rather than the spelling of a context identifier.

Values are parsed using decimal arithmetic, with signs and explicit scale attributes handled before candidate construction. Matching an instant is distinct from matching a start/end interval. A consolidated fact, a segment fact, and a class-of-stock fact are not interchangeable merely because they share a concept and period.

Conflicting or differently rounded facts require care. The implementation retains precision-resolution traces and can prefer facts whose precision is consistent with a statement's calculation network. XML failures and missing fragments remain visible in the trace. The parser does not treat a partially reconstructed document as proof of complete filing semantics.

\subsection{Arithmetic and Dimensional Candidates}
Calculation relationships are grouped by role. For a parent with available children, a direct candidate has the form
\begin{equation}
\widehat{v}_p=\sum_{j\in A}w_jv_j,
\label{eq:sum}
\end{equation}
where $A$ contains the available matching facts and each $w_j$ comes from the relationship. Missing children are recorded alongside the candidate. A sum over available children is not automatically a complete total. If a parent and sibling facts are available, a reverse calculation can isolate a target child:
\begin{equation}
\widehat{v}_t=\frac{v_p-\sum_{j\ne t}w_jv_j}{w_t},\qquad w_t\ne0.
\end{equation}
The implementation compares source, direction, coverage, and supporting terms when ordering arithmetic candidates.

Dimensional candidates use instance facts and supplied definition relationships to identify member sums and reported subtotals. A subtotal is compared within its base dimensional assignment. It is not silently promoted to an entity-wide total. Complete same-context filing sums take priority over certain uncertified dimensional fallback sums. A further fallback can use an observed one-axis subtotal and its two-axis components when stronger evidence is unavailable, subject to excluded-axis checks.

These priorities are task-specific heuristics developed on the released materials. We do not implement the full DQC/Xule applicability logic, and some candidates remain partial or depend on excerpt completeness. The trace preserves the selected mechanism, competing candidates, terms, missing facts, and reasons for priority changes.

\subsection{Negative Facts and Sign Repair}
Generic DQC nonnegative-concept rules identify eligible negative facts for the target period~\cite{dqc}. We apply available axis/member exclusions and deduplicate facts using their context, unit, and value. For an eligible selected negative value $v$, the task-specific sign-repair candidate is $(v,|v|)$.

This transformation is not a universal accounting rule. A negative value can be legitimate for some concepts or scopes, and the generic source rule itself requires interpretation. Eligibility checks and exclusions therefore precede ranking. The ranker only changes a sign-repair prediction when the existing calculated value already equals the absolute value of the existing extracted value. It does not overwrite an unrelated arithmetic reconstruction.

\subsection{Scope Priorities and the Selected Policy}
Several negative facts can remain eligible. The rule baseline orders them by unique explicit-scope evidence, full definition matches, partial-scope contradiction and support priorities, and fewer dimensions. A full match to a local disclosure fragment need not identify the intended audit scope, so enforcing every preference as a hard priority can exclude useful alternatives.

The selected policy, \texttt{v30\_scope\_order\_blend}, retains the scope relaxation introduced in v24. Full definition matching and dimension count become learned features rather than hard selection priorities. Unique explicit-scope evidence and the existing partial-scope priorities remain hard constraints. The partial-scope priorities are active only when no candidate fully matches the definition excerpt and some partial match exists. Thus, this policy does not discard all scope constraints.

Let $C(q)$ be the candidate values extracted from query $q$, and let $\tau(c)$ be the retained lexicographic scope tier. The admitted set is
\begin{equation}
C^*(q)=\{c\in C(q):\tau(c)=\max_{c'\in C(q)}\tau(c')\}.
\end{equation}
Let $c_0$ denote the baseline value. If $c_0\notin C^*(q)$ or fewer than two candidates remain, we retain $c_0$. Otherwise, we rank only $C^*(q)$ using the fused score below. We retain $c_0$ on a leading-score margin of at most $10^{-12}$. With a larger margin, we select the leading candidate $c_1$ and output $(v(c_1),|v(c_1)|)$. The eligibility check in the preceding subsection prevents this procedure from changing an arithmetic reconstruction.

\subsection{Two Complementary Logistic Rankers}
The original branch uses 37 features. They describe scope, amounts, units, precision, fact counts, concept and member terms, signs in other periods, and document order. We group eligible facts by numeric value. Two features summarize the first occurrence of value $c$. Let $i_c$ be its earliest eligible index among all $M$ facts for the target concept across periods. Let $j_c$ be its rank among $K$ distinct eligible values ordered by first occurrence. Both indices start at zero. The features are
\begin{equation}
u_c=\frac{i_c}{\max(1,M-1)},\qquad
r_c=\frac{j_c}{\max(1,K-1)}.
\label{eq:positions}
\end{equation}
Moving a fact from another period can change $u_c$ while leaving $r_c$ fixed. Swapping two eligible values can change both. The second branch is fitted separately on the remaining 35 features.

For branch $b\in\{o,n\}$ (original or without order features),
\begin{equation}
s_b(c)=\sigma\left(\beta_b+\sum_{j\in F_b}w_{bj}\frac{x_j(c)-\mu_{bj}}{s_{bj}}\right),
\end{equation}
where $\sigma$ is the sigmoid and $F_b$ is the branch's feature set. The final ranking score is
\begin{equation}
\rankscore(c)=\tfrac12s_o(c)+\tfrac12s_n(c).
\label{eq:fusion}
\end{equation}
The 0.5/0.5 weights are fixed before the v30 development experiment. We do not search the mixture ratio using that feedback. Removing order features from one branch reduces reliance on a single representation but does not make the fusion order invariant. The scores are candidate-ranking signals, not calibrated correctness probabilities.

\subsection{Query-Balanced Training and Validation}
The eligible Practice subset contains 59 rows corresponding to 45 distinct queries. Let $G$ be the query groups, $K_g$ the candidate count, and $p_{gc}$ the empirical fraction of group $g$'s labels selecting candidate $c$. Each branch minimizes the weighted binary cross-entropy with L2 regularization:
\begin{equation}
\mathcal{L}_b=\sum_{g\in G}\frac{1}{K_g}\sum_{c\in C(g)}
\ell(p_{gc},s_b(c))+\frac{\|w_b\|_2^2}{2C},
\label{eq:loss}
\end{equation}
where $\ell(p,s)=-p\log s-(1-p)\log(1-s)$ and $C=1$. We implement each soft target with a positive binary example of weight $p_{gc}/K_g$ and a negative one of weight $(1-p_{gc})/K_g$, omitting zero-weight entries. Every query therefore contributes total loss weight one, regardless of duplicate-label count. The intercept is unpenalized.

Both branches use \texttt{StandardScaler} followed by logistic regression with a maximum of 2,000 iterations and seed 20261006. In the selected system, the scaler is fitted without weights on the expanded examples. Query balancing applies to the classifier loss, not to the standardization moments. We evaluate weighted standardization separately. Complete query groups are left out during cross-validation, with scalers and classifiers refitted on the remaining groups. This avoids duplicate-query leakage but does not undo earlier feature and rule development on Practice.

The exported predictor evaluates fixed coefficients in pure Python. The original export matches training-library scores over 583 candidates with maximum absolute error $4.44\times10^{-16}$. The alternate export retains the common 37-feature schema with zero coefficients for its two excluded inputs. Neither branch is fitted during inference.

\subsection{Numeric Serialization}
Numeric selection precedes rendering. The selected format uses thousands separators and pads short fractional parts to at least two places, without discarding additional precision. The trace retains exact decimal values and the reason for a fallback zero. The submission contains only the required identifier and two numeric strings. Serialization is treated as an experimental factor because an official language-model judge may respond differently to equivalent numeric representations.

\subsection{Worked Public-Practice Example}
\label{sec:worked}
Consider the released Practice query \texttt{DEV\_000060}, which asks for the reported and corrected derivative nonmonetary notional amount on March 31, 2022. The local \texttt{DEV} identifier denotes Practice here, not the hidden-label development split. This example replays the frozen v30 predictor. It is not a new independent evaluation.

\textit{Evidence and candidates.} Two eligible negative facts remain for the target concept and date. Propane accounts for $-184{,}000$ barrels and refined products for $-685{,}000$ barrels. Both are fixed-price contracts with long positions and three dimensions. Both match the supplied definition role. The query does not explicitly select a product. Neither receives unique-scope priority. The retained tier is $(0,0,0)$ for both, so the hard scope filter admits both values. The sign-repair baseline is $(-184{,}000,184{,}000)$ and satisfies the ranking eligibility guard.

\begin{table}[t]
\caption{Fixed-model scores for the worked Practice query. Values are barrels. Scores are uncalibrated ranking signals.}
\label{tab:worked}
\centering\small
\begin{tabular}{lrrr}
\toprule
Candidate value & Original LR & No-order LR & Mean\\
\midrule
$-184{,}000$ & 0.738435 & 0.694768 & 0.716602\\
$-685{,}000$ & 0.600539 & 0.708046 & 0.654293\\
\bottomrule
\end{tabular}
\end{table}

\textit{Selection and output.} Table~\ref{tab:worked} shows disagreement between branches. Their equal-weight mean selects $-184{,}000$ with margin 0.062309, exceeding the tie guard. The system returns \texttt{-184,000.00} as the extracted value and \texttt{184,000.00} as the calculated value. Sign correction follows the eligible nonnegative rule. It does not sum the two product scopes.

\textit{What the example establishes.} The output matches this row's public label, but an identical query, \texttt{DEV\_000061}, is labeled $(-685{,}000,685{,}000)$. Thus, the trace explains the model's choice without proving a uniquely intended product. The rankers were fitted on these data, so the example cannot establish generalization.

\section{Experiments and Results}
\label{sec:results}
\subsection{Task 1 Results}
Table~\ref{tab:t1} reports final answers and checkpoints separately. The system matches all public labels and scores 1.0 on both online development metrics. The public results check implementation consistency on structures used during development.

\begin{table}[t]
\caption{Task 1 public-label checks and official development scores. The different Test metrics are reported in Table~\ref{tab:t1test}.}
\label{tab:t1}
\centering\small
\begin{tabular}{lrr}
\toprule
Split & Final answer & Checkpoints\\
\midrule
Train & 2,900/2,900 & 5,180/5,180\\
Local development & 290/290 & 518/518\\
Online development & 1.0 & 1.0\\
\bottomrule
\end{tabular}
\end{table}

A recorded complete local pipeline execution took approximately 7.9 seconds with Python 3.11.9. It includes prediction generation, public evaluation, checks, and packaging, and is not a repeated inference-only benchmark. Task 1 requires no GPU or model inference. Both the 580-case development package and the 928-case Test package pass the official format checks.

\begin{table}[t]
\caption{Official Task 1 Test result for \sys{}, published October 28 under frozen scorer 2.0.0. Combined metrics are macro-averaged, not the fraction 927/928.}
\label{tab:t1test}
\centering\small
\begin{tabular}{lr}
\toprule
Metric & Result\\
\midrule
Combined FAC & 0.999167\\
Hidden FAC & 1.000000\\
Combined checkpoint & 0.997500\\
Final answers correct & 927/928\\
Competition rank & Joint 2nd / 27 teams\\
\bottomrule
\end{tabular}
\end{table}

Table~\ref{tab:t1test} reports the official Test metrics. SJX has the same first two ranking keys and the same final-answer count, but a higher Combined checkpoint of 0.999583~\cite{finreason2026task1results}. The raw final-answer fraction is 99.89\%, distinct from the published Combined FAC of 0.999167. Thus, the checkpoint metric separates these otherwise tied outcomes.

The organizers disclose one question with inconsistent wording and a frozen reference answer. The published evaluation retains that question without correction or exclusion. We report the released scores unchanged. The announcement does not identify our erroneous case or show that it is the disputed question. No adjusted score or additional correct answer is claimed.

\subsection{Task 1 Sensitivity to Intermediate Precision}
\label{sec:precision}
After the competition we replayed all 3,190 publicly labeled questions with the original programs, inputs, and final answer formats. The unmodified solver reproduced every saved prediction. At each numeric checkpoint we then replaced the value available to subsequent expressions with either its parsed display string or a value rounded half up to a fixed number of decimal places. We left categorical and Boolean values unchanged. The fixed-precision runs deliberately override exact checkpoint requirements to test sensitivity. We scored final answers with the public toolkit and retained all questions in the denominator, including the 352 without checkpoints.

\begin{table}[t]
\caption{Task 1 replay on public labels. Each cell counts questions. Changed means that at least one stored numeric value differs from the original. Errors include one undefined division in the two-decimal training run.}
\label{tab:precision}
\centering\small
\setlength{\tabcolsep}{4pt}
\begin{tabular}{lrrrr}
\toprule
& \multicolumn{2}{c}{Train (2,900)} & \multicolumn{2}{c}{Local dev. (290)}\\
\cmidrule(lr){2-3}\cmidrule(lr){4-5}
Value passed forward & Changed & Errors & Changed & Errors\\
\midrule
Original state & 0 & 0 & 0 & 0\\
Displayed checkpoint & 9 & 2 & 1 & 0\\
Fixed 6 decimals & 448 & 31 & 56 & 3\\
Fixed 4 decimals & 498 & 89 & 63 & 15\\
Fixed 2 decimals & 743 & 406 & 104 & 68\\
\bottomrule
\end{tabular}
\end{table}

Only ten questions had a stored value changed by feeding back their displayed checkpoints (Table~\ref{tab:precision}). The same risk classification program produced both errors. In these cases, $4.995$ rounded to $5.00$ and $7.995$ to $8.00$. Across both public splits, 5,335 of 5,698 checkpoints require exact values, 165 require decimal rounding, and 198 are nonnumeric. This distribution explains why reusing a displayed result rarely alters the computation.

Fixed rounding can also affect a subtraction. In one local development question, liabilities rise from \$55,000 to \$70,000 while current assets remain \$127,000. The decrease in the current ratio is $127/55-127/70\approx0.494805$, which rounds to $0.49$. Rounding the two ratios first yields $2.31-1.81=0.50$. Across both splits, forced two-decimal rounding produces 468 errors among 2,970 numeric answers and six among 220 categorical answers. At six decimals, all 34 errors are numeric. The stress test therefore measures a different risk from reusing the specified display values. Neither comparison estimates a gain on hidden Test questions.

\subsection{Task 3 Development Comparisons}
We fit the rankers on Practice and select policies using development feedback. Test inputs support label-free comparisons of predictions. We had no access to individual development or Test answers.

Table~\ref{tab:versions} summarizes the main development trajectory. Every listed row has 100\% judge coverage on 680 cases. Historical versions combine multiple changes, so their differences do not identify the independent contribution of each component.

\begin{table}[t]
\caption{Task 3 development trajectory with complete judge coverage. LR denotes logistic regression and RF denotes random forest.}
\label{tab:versions}
\centering\small
\begin{tabularx}{\columnwidth}{lXr}
\toprule
Run & Main configuration & ACC (\%)\\
\midrule
v2 & Early rule baseline & 80.15\\
v3 & Generic sign-rule handling & 95.44\\
v13 & Scope and arithmetic refinements & 97.79\\
v16 & v13 values, grouped numeric output & 98.09\\
v20 & Same-tier LR/RF consensus & 98.24\\
v21b & Same-tier logistic ranking & 98.53\\
v24 & Original LR with relaxed scope tiers & 98.68\\
v28 & v24 values, decimal padding & 98.82\\
\textbf{v30} & \textbf{v28 tiers, two-branch LR fusion} & \textbf{98.97}\\
\bottomrule
\end{tabularx}
\end{table}

The selected v30 system has 673 correct-category outcomes out of 680. Its deterministic Practice score is 187/332 (56.33\%). Direct comparison is difficult because the splits differ in rule composition and evidence completeness, and Practice uses a deterministic scorer while official development judging includes a language model. Practice has also informed implementation and parameter fitting.

\subsection{Controlled Scope and Model Comparisons}
\label{sec:ablations}
The historical v21b policy retains full-definition matching and dimension-count priorities. v24 relaxes both, changing four development numeric pairs and improving aggregate correctness by one case. Relaxing dimension count alone (v25) also scores 98.68\%, but differs from v24 on three predictions. Relaxing only full matching produces the same output as v21b. These interactions show why a tie does not establish that a feature is irrelevant.

Table~\ref{tab:ablations} compares later variants. All use the same arithmetic solver and numeric format as their indicated parent. The changed-pair counts describe predictions, not known repairs. In particular, v30 changes two development pairs relative to v28 and gains one correct-category outcome. The aggregate receipt does not reveal which changed case is correct.

\begin{table}[t]
\caption{Controlled development comparisons. D/T count changed numeric pairs on development/Test relative to the parent. All scored rows have 100\% judge coverage. A dash indicates no submission.}
\label{tab:ablations}
\centering\small
\setlength{\tabcolsep}{3pt}
\begin{tabularx}{\columnwidth}{llXrr}
\toprule
Run & Parent & Change & D/T & ACC (\%)\\
\midrule
v29 & v28 & Soften partial support & 4/0 & 98.82\\
\textbf{v30} & v28 & \textbf{Two-LR fusion} & 2/3 & \textbf{98.97}\\
v31 & v30 & Neutralize order inputs & 2/1 & 98.82\\
v32 & v30 & Coherent context features & 0/1 & ---\\
v33 & v30 & Add RF, weight 0.5 & 8/7 & 98.68\\
v34 & v30 & Weighted standardization & 4/1 & 98.38\\
\bottomrule
\end{tabularx}
\end{table}

v29 relaxes only the partial-support-count priority, retaining the unique-scope and contradiction priorities. It yields no aggregate gain. v30 instead keeps the v28 tiers and uses Eq.~\eqref{eq:fusion}, giving the best complete-coverage result in our records. The two branches require 90 fits for leave-one-query-out validation over 45 groups. Versions v28, v29, and v30 each match 50/59 public labels. This local tie does not predict the observed development ordering.

v32 requires context-related features to describe one coherent fact context rather than combining evidence across contexts, then refits the models. Its development archive is byte-identical to v30 and is not resubmitted. v33 combines the two LR scores with an RF score using weights 0.25/0.25/0.5. The RF has 64 trees, maximum depth three, and a minimum of two samples per leaf. v34 passes the query weights to both scaler and LR, with scaler moments independently checked against the intended group weighting in every fit. Both variants retain 50/59 grouped validation matches but reduce development correctness by two and four cases, respectively. More coherent features or a more flexible model do not provide an observed gain under this limited supervision.

\subsection{Which Order Feature Changes the Prediction?}
\label{sec:order}
We examined every query in the ranking data with at least two eligible values. For each query we permuted complete XML elements for the target concept across all periods, preserving their bytes. We used one reversal and seven shuffles with Python seeds 20261020 through 20261026. We verified equality of parsed contexts and fact multisets after each permutation. Some permutations repeat, so we report both the number of affected groups and the number of changed trials.

We replayed v30 and v31 and added two controls that fix just one raw input from Eq.~\eqref{eq:positions} at 0.5 before standardization. Model parameters, fusion weights, and scope rules remain fixed. These controls do not use Test labels.

\begin{table}[t]
\caption{Sensitivity to XML order. Counts are groups affected (at least one change) and individual trials changed, each relative to the same policy on the original input. P, D and T denote Practice, development and Test.}
\label{tab:order}
\centering\small
\setlength{\tabcolsep}{4pt}
\begin{tabular}{lrrrrrrrr}
\toprule
&\multicolumn{4}{c}{Groups}&\multicolumn{4}{c}{Trials}\\
\cmidrule(lr){2-5}\cmidrule(lr){6-9}
Configuration & P & D & T & All & P & D & T & All\\
\midrule
v30 & 2 & 5 & 3 & 10 & 8 & 16 & 13 & 37\\
Fix $u$ & 2 & 6 & 3 & 11 & 8 & 17 & 13 & 38\\
Fix $r$ & 1 & 0 & 1 & 2 & 4 & 0 & 6 & 10\\
Fix both (v31) & 0 & 0 & 0 & 0 & 0 & 0 & 0 & 0\\
\midrule
Total evaluated & 6 & 19 & 21 & 46 & 48 & 152 & 168 & 368\\
\bottomrule
\end{tabular}

\end{table}

Fixing relative rank $r$ reduced the number of affected groups from ten to two, while fixing only the position $u$ left eleven (Table~\ref{tab:order}). Fixing both eliminated changes in these trials. The stable variant v31 nevertheless scored one fewer correct case on official development. These controls isolate sensitivity under finite perturbations. They cannot identify which ordering gives the intended answer.

\textit{A controlled replay of the worked example.} In Section~\ref{sec:worked}, propane and refined products occupy positions six and seven among eight facts. We placed these two elements in every ordered pair of distinct positions, preserving the relative order of the other six. The resulting $8\times7=56$ arrangements include the original. All non-position features and scope tiers remained unchanged. In all 28 arrangements with propane first, v30 chose propane. In the other 28 it chose refined products. Fixing only $u$ gave identical choices. Fixing $r$ alone or fixing both inputs selected refined products in all 56 arrangements. Either choice matches exactly one of the two conflicting public labels.

\subsection{Category Results and Remaining Uncertainty}
Table~\ref{tab:t3test} reports the selected v30 development counts alongside Test. The seven development non-A outcomes comprise five sign cases and two dimensional cases. Official structural-, extraction-, and calculation-error rates are 0, 0.15\%, and 0.88\%, with full judge coverage. The provisional accuracy was 98.68\%. We report the completed 98.97\% result.

We also explored missing dimensional subtotals. A strict variant (v36) requires a complete declared partition and sibling reconciliation. It changes no output. A relaxed variant (v37) accepts identical nonempty observed secondary support, retaining context, overlap, and conflict checks. It changes two development pairs and no Test pairs. Observed support does not prove completeness, and incomplete judging prevents a clean accuracy comparison. Neither variant is adopted.

\subsection{Task 3 Final Test Results}
\label{sec:test3}
The official Test leaderboard reports \sys{} at 93.97\% ACC, joint nineteenth among 23 teams~\cite{finreason2026task3results}. With all 680 cases evaluated, the uniquely implied correct count is 639. Structural-, extraction-, and calculation-error rates are 0, 1.91\%, and 4.12\%, corresponding to 0, 13, and 28 cases. These are aggregate judge classifications. They do not disclose per-case answers or errors.

\begin{table}[t]
\caption{Task 3 development and final Test comparison for \sys{}. Rule IDs share the prefix DQC\_US\_. Correct counts follow the published rounded rates and full denominators.}
\label{tab:t3test}
\centering\small
\setlength{\tabcolsep}{4pt}
\begin{tabular}{lrrr}
\toprule
Category & Dev. correct & Test correct & Test ACC (\%)\\
\midrule
Sign (0015) & 157/162 & 144/162 & 88.89\\
Dimensional (0117) & 52/54 & 31/54 & 57.41\\
Calculation (0126) & 464/464 & 464/464 & 100.00\\
\midrule
All & 673/680 & 639/680 & 93.97\\
\bottomrule
\end{tabular}
\end{table}

The Test result is 5.00 percentage points below development, or 34 fewer A-category outcomes across equally sized but different case sets. Table~\ref{tab:t3test} shows 13 fewer correct sign cases and 21 fewer correct dimensional cases. The calculation count is unchanged. Dimensional verification contributes 23 of the 41 Test errors, despite representing only 54/680 cases. Its 57.41\% Test accuracy contrasts with 96.30\% on development, making dimensional verification the clearest category-level weakness. The remaining 18 errors occur in sign verification. These category totals do not identify which internal component caused an error.

Averaging the three rule accuracies with equal weights gives 97.74\% on development and 82.10\% on Test. This descriptive measure gives the 54 dimensional cases the same weight as the 464 calculation cases, making the loss on the smaller category more visible. The official score weights cases equally. The joint leaders score 97.79\% (665/680), comprising 148/162 sign, 53/54 dimensional, and 464/464 calculation cases. Dimensional verification accounts for 22 of the 26 additional correct outcomes.

These Test outcomes were unavailable during selection, and we make no claim that v30 improves Test accuracy over v28 or another unscored variant. The public score belongs to the team's last valid upload. Its association with v30 relies on the acceptance record and team confirmation, not a hash published by the organizer.

\subsection{What Can Public Ranking Accuracy Measure?}
\label{sec:ties}
Of 45 distinct Practice queries used for ranking, 39 have a single eligible value and account for 44 rows. Among the remaining six queries, four have two candidate values, one has three, and one has four. Each candidate in these six groups appears exactly once as a reference answer for its query. Thus all $4\binom{2}{2}+\binom{3}{2}+\binom{4}{2}=13$ within-query pairs tie in label frequency.

For a query $g$, let $n_{g,v}$ count references to value $v$, let $n_g$ count its rows, and let $h(g)$ choose one eligible value. On this subset the observed label frequencies imply
\begin{equation}
\frac{\sum_g n_{g,h(g)}}{\sum_g n_g}
=\frac{44+6}{59}=\frac{50}{59}.
\label{eq:tie}
\end{equation}
Every deterministic selector restricted to these candidates attains this value. For example, choosing the earliest or the latest candidate reverses all six ambiguous decisions while preserving the score. A predictor allowed to return other values can score lower. This result concerns only the public ranking subset.

The loss in Eq.~\eqref{eq:loss} can still vary. A single-candidate group has target one, while each candidate in a group of size $K_g>1$ has target $1/K_g$. A classifier can exploit features correlated with group size without learning which value is intended within a group. A 16-member query-bootstrap ensemble reduced mean soft-label cross-entropy from 0.143544 to 0.131899, yet the 80\% agreement policy left all v24 predictions unchanged. A lower loss therefore gives no direct evidence of better candidate choice.

\subsection{Numeric Formatting and Judge Coverage}
\label{sec:format}
Two earlier changes alter serialization only. v13 to v16 adds thousands separators. All 3,384 values across 1,692 cases remain numerically equal, while official development accuracy rises from 97.79\% to 98.09\%. v24 to v28 pads decimals and rises from 98.68\% to 98.82\%, again without changing numeric values. Parenthesized negative numbers (v27) score 94.56\%. These are formatting-associated judge outcomes, not evidence of better financial arithmetic. We did not repeat judging sufficiently to separate formatting effects from possible judge variability.

Later receipts expose a more consequential denominator issue. v35 removes thousands separators from v30 while retaining decimal padding. Version v38 retains separators but removes padding. Both preserve all 3,384 numeric values. Table~\ref{tab:coverage} reports their saved October 26 receipts alongside v37. Under Eq.~\eqref{eq:coverage}, the displayed 100\% for v35 corresponds to only nine valid judge labels, with 671 cases outside the accuracy denominator.

\begin{table}[t]
\caption{Development receipts and possible full-set accuracy with observed judge labels held fixed. Counts follow uniquely from the rounded rates and $N=680$.}
\label{tab:coverage}
\centering\small
\setlength{\tabcolsep}{4pt}
\begin{tabular}{lrrrr}
\toprule
Run & ACC (\%) & $J$ (\%) & $A/V$ & Full set (\%)\\
\midrule
v30 & 98.97 & 100.00 & 673/680 & 98.97\\
v35 & 100.00 & 1.32 & 9/9 & 1.32--100.00\\
v37 & 98.96 & 99.26 & 668/675 & 98.24--98.97\\
v38 & 99.12 & 99.85 & 673/679 & 98.97--99.12\\
\bottomrule
\end{tabular}
\end{table}

All four submissions contain 680 predictions. Holding the $V$ observed labels fixed, the $N-V$ missing judgments could add between zero and $N-V$ correct outcomes. The resulting bounds on hypothetical full-set accuracy are
\begin{equation}
100\frac{A}{N}\ \leq\ \acc_{\mathrm{full}}\ \leq\
100\frac{A+N-V}{N}.
\end{equation}
These bounds require no assumption about which cases lack judgments. They describe possible completions of the receipts and do not quantify sampling uncertainty or change official scores.

Even if every missing judgment favored v37, it could only tie v30. For v38, a single missing judgment separates a tie from a one-case gain. The nine valid judgments for v35 leave almost the entire range open. We therefore required complete judge coverage for subsequent adoption decisions. This post hoc criterion was local to our team. The selected v30 development result and the published Test result each cover all 680 cases.

\section{Independent Validation and Language-Model Review}
\label{sec:review}
\subsection{Independent Arithmetic and Arelle}
To investigate remaining scope ambiguity, we implemented an independent decimal/XML review of dimensional calculations. Among 54 development dimension cases, it reproduces 52 baseline numeric pairs and finds 50 that pass its implemented local applicability checks. The checker does not implement every DQC/Xule condition. Failure of a local check is not proof that the baseline answer is wrong.

We separately used Arelle 2.46.1~\cite{arelle} on 28 selected development cases after obtaining 54 generic schemas and dependencies. All 28 loads complete without missing-schema-file errors. Eight have no validation errors, while the others include issues such as missing extension declarations in supplied fragments. The target-fact dimension checks do not eliminate a new negative-value candidate. Generic XBRL validation therefore supplies useful structural diagnostics but does not uniquely identify the intended audit answer in this study. We do not equate basic Arelle validation with full DQC execution.

\subsection{Evidence-Constrained Qwen3-14B Review}
Qwen3-14B~\cite{qwen} was a separate review experiment, not part of the submitted predictor. We used fp16 inference on two TITAN RTX 24\,GB GPUs, greedy decoding, seed 20261014, and no fine-tuning. Packets contained query evidence and candidates, excluding case identifiers, split names, answers, and baseline choices. Three synthetic controls cover explicit North scope, explicit South scope, and unspecified scope. Each control and real query is presented in two orders. Adoption requires passing controls, agreeing across orders, and surviving original-source inspection. Stability alone is insufficient.

\begin{table}[t]
\caption{Exploratory Qwen3-14B review, including controls. No configuration produced an adopted change.}
\label{tab:llm}
\centering\small
\begin{tabularx}{\columnwidth}{Xrr}
\toprule
Configuration & Outputs & Controls passed\\
\midrule
Initial non-thinking & 15 & 5/6\\
Explicit concept fields, non-thinking & 6 & 4/6\\
Explicit concept fields, thinking & 44 & 6/6\\
\bottomrule
\end{tabularx}
\end{table}

In the final configuration, 38 real-query outputs comprise 28 abstentions, six selections, and four invalid final-JSON outputs. None of the six selections agrees validly across the opposite ordering. Unsupported reasoning includes equating a missing parent with a reported zero and choosing an undimensioned fact without establishing its scope.

After inconsistent results in ten sign queries, we curtailed the planned 74 calls and completed nine dimension queries in both orders. The 44 outputs include controls and cover only a small development subset. Across configurations, 65 outputs and about 59.2 minutes of generation are recorded, excluding loading and downloads. Some final-configuration outputs reach the 2,048-token limit. These resource and protocol limits prevent general conclusions about larger models or other review methods.

\section{Discussion and Limitations}
\label{sec:limits}
\subsection{What the Test Errors Do and Do Not Identify}
\label{sec:errorlimits}
The judge classified 13 Task 3 errors as extraction errors and 28 as calculation errors. These categories describe outcomes. Neither identifies the failing component. Since the logistic rankers only refine eligible sign repairs, the 23 dimensional errors cannot be assigned directly to them.

For example, a subtotal may be wrong because the excerpt omits a necessary fact or because the solver chooses a narrower disclosure. Both mechanisms are consistent with our development checks. We lack the individual Test references needed to distinguish them. Full judge coverage on both splits rules out missing judgments as an explanation for the five-point drop.

\subsection{Selection Bias, Order Features, and Label Ambiguity}
Repeated development feedback from v2 through v38 influenced the selected configuration. The 98.97\% development result may reflect that selection, differences in case difficulty, or judge variability. With 45 queries for 35--37 features, the rankers remain vulnerable to overfitting despite regularization and grouped validation.

The fitted coefficients help explain the replay. Dividing each coefficient by its feature scale in the original branch gives a logit change of $+0.0654$ for a unit increase in $u$ and $-1.1642$ for a unit increase in $r$, holding other inputs fixed. With two candidates, the earlier one has $r=0$ and the later one $r=1$. In the worked example, swapping adjacent candidates changes each $u$ by just $1/7$, but each $r$ traverses its full range. The other branch and the scope filter limit how far this observation generalizes.

A one-case development advantage gives little reason to rely on XML order when producers can freely reorder facts. We have no correctness scores for the reordered Test inputs.

Equation~\eqref{eq:tie} explains why grouped validation alone cannot resolve this tradeoff. Holding out an entire query prevents duplicate leakage, but a held-out group with equal label counts still cannot distinguish two eligible selections. A more informative evaluation would record the requested member explicitly or allow an ambiguity label.

\subsection{Task 1 Adaptation and Semantic Assumptions}
Inspecting Test questions extended our library, so Task 1 measures performance after adaptation. Independent checks can still share a mistaken interpretation. For instance, we interpreted the cumulative discount factor as $(1+r)^{-n}$ and recorded that decision. A second program using the same convention cannot tell us whether the question writer intended the reciprocal. The published results do not identify the missed question.

\subsection{Transferability and Open-Ended Questions}
\label{sec:transfer}
For open-ended financial questions, a semantic parser could propose a typed program and bind each operand to its source. Unit and constraint checks would then precede execution. A useful test would hold out entire formula families and score program selection separately from arithmetic conditional on a correct program.

For audit verification, changes in taxonomy, units, or extension members can alter which facts qualify. An evaluation across issuers and reporting formats should hold out entire filings, validate concept mappings, and include reordered versions of each document. We have not tested either transfer setting.

\subsection{Reproducibility and Evidence Limits}
We verified the stored Task 1 predictions against the public inputs before the precision replay. For Task 3, the archived v30 snapshot includes both fitted models, the selection policy \nolinkurl{ranker_scope_order_blend}, and the numeric format \nolinkurl{grouped_fixed2}. Our local verification covered 36 files and 56 snapshot tests and reproduced the development output byte for byte. Both final predictors run on CPU without language-model calls. The GPU experiments in Section~\ref{sec:review} were separate.

The receipts confirm prediction uploads on September 29 for Task 1 and October 19 for Task 3. Independent reproduction of official judging would require the withheld evaluation material.

\section{Conclusion}
Reusing a correctly displayed checkpoint can change a later decision. On public Task 1 data, the two errors caused by feeding back displayed values arose at risk thresholds. For Task 3, changing the relative order of eligible facts altered a sign repair even when every financial value was preserved. Equal label frequencies made this behavior invisible to accuracy on the ranking subset. Reporting perturbation results alongside accuracy exposes that distinction.

Dimensional verification accounts for 23 of the 41 Task 3 Test errors. A useful follow-up would annotate whether each necessary fact is present, whether the solver constructs a correct subtotal, and whether it selects that subtotal. These annotations would separate missing evidence from selection errors.

\section*{Acknowledgment}
OpenAI Codex assisted in generating and revising manuscript text throughout the abstract and Sections I--IX, the LaTeX diagram in Fig.~\ref{fig:pipeline}, and implementation and analysis code described in Sections IV--VII. Reported numerical results are supported by retained execution records and official evaluation results. The authors are responsible for the final content.

\newpage
\bibliographystyle{IEEEtran}
\bibliography{references}
\end{document}